\documentclass[sigconf,nonacm]{acmart}
\usepackage{booktabs}
\usepackage{tikz}
\usetikzlibrary{positioning,arrows.meta,calc,fit,backgrounds,shapes.geometric}
\usepackage{listings}
\begin{document}

\title{GLIMPSE: Grounding LLM Agents In Live Map Services through Probing, Sampling, and Execution}

\author{Marzieh Mehdizadeh}
\affiliation{\institution{Microsoft}\city{}\country{USA}}
\email{mmehdizadeh@microsoft.com}

\author{Nathan Brown}
\affiliation{\institution{Microsoft}\city{}\country{USA}}
\email{Nathan.Brown@microsoft.com}

\author{Ricardo Castro Garcia}
\affiliation{\institution{Microsoft}\city{}\country{USA}}
\email{Ricardo.Castro@microsoft.com}

\begin{abstract}
Analysts working with ArcGIS ask questions about features that satisfy several spatial conditions, such as buildings inside a study area but outside a flood zone. Answering them means finding the right layers among hundreds of public ArcGIS services, getting exact field codes, and composing spatial filters. In 2025 we built a retrieval-augmented generation (RAG) proof of concept that embeds a 730-layer catalog, retrieves candidate layers, and asks an LLM to write an executable operation plan in a single pass. Its failures share one cause: the generator guesses stored codes, field names, and which near-duplicate layer is authoritative, and it cannot tell that a layer has gone offline. We present GLIMPSE, a re-implementation on the Microsoft Agent Framework with agents hosted in Microsoft Foundry, built around \emph{closed-loop grounding}: the agents search the catalog, inspect live schemas, sample stored values, test every WHERE clause against the live service, and use a deterministic verifier to guide bounded revisions. On GeoPlan-Bench, a new 291-query benchmark whose 255 generated queries are verified by execution, GLIMPSE reaches 86.7--88.8\% execution accuracy, against 11.2\% for the 2025 system and 26.6\% for the same RAG pipeline with gpt-5.5 (173 versus 1 discordant queries, $p<0.001$). We compared retrieval methods, feedback without tools, and tool-call budgets. Placing the RAG pipeline's own dense retriever inside the loop raises accuracy from 26.6\% to 88.8\%, with no statistically significant difference from catalog navigation on this benchmark. Giving the RAG pipeline the verifier's feedback without tools did not significantly improve accuracy (11.2\% to 11.9\%). Capping the agent's tool calls traces a steady dose--response curve from 0\% at zero calls to 87.4\% without a cap, and removing value sampling alone costs 15 points. With the loop, gpt-5.4-mini scores 87.4\% at \$0.034 per query, cheaper than the 2025 system.

\end{abstract}

\keywords{GeoAI, LLM agents, ArcGIS, geospatial data retrieval, spatial analytics, retrieval-augmented generation, Microsoft Agent Framework, Microsoft Foundry}

\maketitle

\section{Introduction}
\label{sec:intro}

Public-sector geographic information is published as thousands of ArcGIS map and feature services. Our study covers public map services across three U.S. counties and national layers. Every service exposes a SQL-like REST query endpoint~\cite{esri_rest}. Planners, engineers, and analysts query these layers daily, both to retrieve data and to run spatial analytics. Consider a request for commercial buildings inside a study area but outside a flood zone. Answering it means finding a national building-footprint layer, the county's park boundary, and the right one of three flood-zone layers, looking up their stored codes, and chaining spatial filters. A GIS analyst can spend hours on such a request.

In 2025 we built a proof of concept that translates such requests into an executable \emph{geospatial instruction plan}: a JSON program of attribute queries and spatial predicates over ArcGIS layer URLs. Like most LLM applications of that period, the system was built around retrieval-augmented generation (RAG)~\cite{lewis2020rag,gao2023ragsurvey}. It scraped a catalog of 730 layers, embedded LLM-written layer summaries into a vector store, retrieved the top-20 layers per request, reranked them, and asked an LLM to write the plan.

Revisiting that system a year later, we found that its failures share one cause: the generator has to guess facts that a single retrieval pass cannot give it. There are three such gaps:
\begin{enumerate}
    \item \textbf{Layer choice needs more than similarity.} Layers form a hierarchy (jurisdiction $\rightarrow$ service $\rightarrow$ layer $\rightarrow$ field $\rightarrow$ coded value), and near-duplicates abound. The correct layer is often not the one with the most similar summary; telling candidates apart requires looking at their fields and data.
    \item \textbf{The decisive facts are not in the index.} A correct plan hinges on exact field names and stored literal codes. An LLM cannot recover these from a summary, and the services can report them at query time.
    \item \textbf{The catalog drifts.} Thirteen months after our scrape, 51.8\% of catalog layer URLs no longer resolve. Nearly all of them (374 of 378) belonged to one county server that was retired; in the other jurisdictions 5.3\% of layers became unusable. Either way, a vector index has no signal of staleness, so a RAG system keeps generating plans against dead endpoints.
\end{enumerate}

We re-implemented the system on the Microsoft Agent Framework (MAF)~\cite{maf2025} with agents hosted in Microsoft Foundry. The agents search the catalog with tools, the way coding agents search repositories~\cite{yang2024sweagent}: they grep names, browse services, and inspect live layer schemas. They ground every WHERE clause by sampling distinct values and executing it against the live service. The plans they emit reference catalog IDs rather than URLs, and a deterministic verifier closes a bounded repair loop. We call this cycle of search, inspect, sample, test, and revise \emph{closed-loop grounding}, or simply \emph{the loop}, and the resulting method \textbf{GLIMPSE}: \textbf{G}rounding \textbf{L}LM agents \textbf{I}n live \textbf{M}ap services through \textbf{P}robing, \textbf{S}ampling, and \textbf{E}xecution.

Our contribution is to measure the effect of inspecting live services and sampling stored values at query time, rather than to introduce these operations. Our central question is what produces the gain: the retriever, the model, the verifier's feedback, or the loop. Three controlled experiments answer it. Putting the RAG pipeline's own dense retriever inside the loop recovers almost all of the gain, and swapping it for catalog navigation changes nothing significant. Feeding the verifier's feedback to the RAG pipeline without tools does not help. Capping the number of tool calls the agent may make lowers accuracy steadily, and removing value sampling, the step that reads stored codes, causes the largest single loss.

\paragraph{Contributions.}
\begin{itemize}
    \item \textbf{A case study.} We describe the 2025 proof-of-concept RAG pipeline and an analysis of why it fails (Section~\ref{sec:baseline}).
    \item \textbf{GLIMPSE, a tool-grounded agentic method without a vector index.} It is built from MAF workflows and Foundry prompt agents and uses catalog search, live schema and value grounding, ID-grounded plans, and verifier-driven repair. An optional web-discovery extension finds and validates public layers that are missing from the catalog (Section~\ref{sec:method}).
    \item \textbf{GeoPlan-Bench with execution-verified generation.} The benchmark has 291 requests: 36 hand-written ones over three counties, including five unanswerable requests, and 255 generated ones, 50 of which require scoping a national layer to a county. The generator samples plans from curated concepts, keeps only those whose every step narrows a non-empty result on the live services, enumerates equivalent readings as alternative references, and rewords the request under a deterministic faithfulness check, with no model deciding the answer. Plans are scored by \emph{execution accuracy}, the Jaccard overlap of returned feature sets against executed references, adapted from text-to-SQL evaluation~\cite{zhong2017seq2sql,yu2018spider,li2023bird} (Section~\ref{sec:benchmark}).
    \item \textbf{A causal decomposition of the loop.} Beyond the system comparison, we isolate the retriever (dense retrieval versus navigation inside the same loop), feedback without agency (verifier-driven repair of RAG plans), each grounding step (one-at-a-time removal), and the amount of interaction (a tool-call budget from 0 to unlimited), with paired exact tests and Holm correction. We also report a failure taxonomy that includes jurisdictional scoping of national layers, and quantify catalog drift (Section~\ref{sec:results}).
\end{itemize}

\section{Related Work}
\label{sec:related}

\paragraph{LLMs for GIS.}
Li and Ning propose \emph{autonomous GIS}, in which an LLM decomposes a spatial question into a solution graph of operations and generates code to run it~\cite{li2023autonomousgis}; a later research agenda places data retrieval among its core functions~\cite{li2025autonomousgisagenda}. GeoGPT chains LLM reasoning with GIS tools~\cite{zhang2023geogpt}, GIS Copilot embeds an agent in desktop GIS~\cite{akinboyewa2024giscopilot}, and GeoAgent combines code execution and retrieval with tree search for geospatial data processing~\cite{chen2024geoagent}. Mai et al.\ survey foundation models for GeoAI~\cite{mai2024geoai}. These systems generally assume the data is already local. We study the \emph{discovery} problem that precedes analysis: finding the right layer, field, and code among hundreds of remote, drifting services.

\paragraph{Geospatial data retrieval with LLMs.}
LLM-Find selects a source from a predefined list, reads a per-source handbook of metadata and access details, and writes and debugs retrieval code~\cite{ning2024llmfind}. The GeoQA Portal decomposes requests across agents and uses word-vector search to match data~\cite{feng2025geoqa}. OGD4All combines semantic retrieval over 430 Zurich open-government datasets with agentic code generation, and its 199-question benchmark includes unanswerable questions~\cite{siebenmann2026ogd4all}. These systems show that agents can retrieve geospatial data; they do not ask which part of the agent produces the gain. We hold the retriever fixed and vary the loop around it, give a single-pass pipeline the same verifier without tools, and cap the agent's interaction, and we study a catalog whose services drift out from under the index.

\paragraph{Retrieval versus tool use.}
RAG conditions generation on retrieved passages~\cite{lewis2020rag,gao2023ragsurvey}. Tool-using agents interleave reasoning with actions~\cite{yao2023react,schick2023toolformer}. SWE-agent shows that the design of the agent--computer interface (search, open, and inspect commands) drives agent performance on repository-scale tasks~\cite{yang2024sweagent,jimenez2024swebench}. Our catalog tools apply the same idea to a geospatial service catalog. Long retrieved contexts are also used unevenly by LLMs~\cite{liu2024lostmiddle}; our ablation tests whether a dense retriever, used iteratively by the agent, is a worse search tool than lexical search and browsing.

\paragraph{Text-to-SQL and spatial query languages.}
Our task is close to text-to-SQL with schema linking~\cite{lei2020schemalinking}: the system must map mentions to layers and fields and emit a query. We borrow execution-based evaluation from that literature~\cite{zhong2017seq2sql,yu2018spider,li2023bird}. We also borrow decomposition and self-correction~\cite{pourreza2023dinsql}, which our verifier loop implements with deterministic rather than LLM feedback~\cite{shinn2023reflexion,madaan2023selfrefine}. Spatial variants follow the same pattern. Text-to-OverpassQL translates requests into OpenStreetMap queries and scores them by execution~\cite{staniek2024overpassql}; GeoSQL-Eval evaluates PostGIS query generation across 82 thematic databases~\cite{hou2025geosqleval}; and a multi-agent spatial text-to-SQL framework gains 11 points from an execution-based review stage~\cite{kazazi2025spatialsql}. Our results refine that last finding: review helps when the reviewing agent can query the data, and not when feedback is passed to a generator without tools. Unlike these settings, our ``database'' is a federation of independently administered services whose schemas and availability change over time. Klein et al.\ document the analogous \emph{reference rot} of scholarly links~\cite{klein2014referencerot}.

\paragraph{Benchmarks for GIS agents.}
GeoBenchX evaluates tool-calling agents on multistep geospatial tasks, including unsolvable ones, with an LLM judge~\cite{krechetova2025geobenchx}. GeoAgentBench executes agents in a sandbox of 117 GIS tools and scores parameter accuracy~\cite{yu2026geoagentbench}. GISAgentBench draws 349 tasks from GIS Stack Exchange and scores outputs against exact ground-truth files~\cite{pothuri2026gisagentbench}. These benchmarks target analysis workflows over given data. GeoPlan-Bench targets the step before them, finding and querying the right layers in a live catalog, and it is generated by execution: every reference is a plan that narrows a non-empty result on the live services, and no model decides the answer.

\paragraph{Agent frameworks.}
Multi-agent orchestration frameworks such as AutoGen~\cite{wu2023autogen} and LangGraph~\cite{langgraph2024} (used by our 2025 system) provide the building blocks. The Microsoft Agent Framework adds typed workflow graphs and first-class hosting of agents as versioned Foundry prompt agents~\cite{maf2025}.

\section{Task and Plan Language}
\label{sec:problem}

Given a natural-language request $q$ and a layer catalog $\mathcal{C}$, the system produces a plan
$P = \langle s_0, s_1, \dots, s_n\rangle$. The first step, $s_0 =$ \textsc{result\_output}$(\ell_0, w_0)$, selects the target layer $\ell_0 \in \mathcal{C}$ filtered by a SQL predicate $w_0$. Each subsequent step $s_i = (\mathit{op}_i, \ell_i, w_i[, d_i])$ applies a spatial filter with
$\mathit{op}_i \in \{\textsc{intersects}, \textsc{disjoint}, \textsc{within\_distance}\}$ against the features of $\ell_i$ that satisfy $w_i$. The distance $d_i$ is used only by \textsc{within\_distance}.
The plan denotes the set of target features
\[
\llbracket P \rrbracket = \{ f \in \ell_0 \mid w_0(f) \wedge \textstyle\bigwedge_{i\geq1} \mathit{op}_i\big(f, \{g\in\ell_i \mid w_i(g)\}; d_i\big) \}.
\]
A deterministic engine evaluates plans. It pushes attribute and envelope filters to the ArcGIS REST query endpoint, evaluates predicates in EPSG:5070, and switches to server-side per-feature tests when a constraint layer exceeds 30{,}000 features. The plan language, its JSON encoding, and the operation set are unchanged from the 2025 proof of concept. This keeps the comparison architectural rather than representational.

\paragraph{Catalog.}
$\mathcal{C}$ is the scraped \emph{silver} catalog used in the 2025 proof of concept. It holds 730 layers across three U.S. counties and four national layers (the national layers cover census tracts, FEMA flood hazard, USA Structures, and wetlands). Each entry carries a URL, the service path, the group path, keywords, an LLM-written summary, and a field list.

\section{The 2025 RAG Pipeline}
\label{sec:baseline}

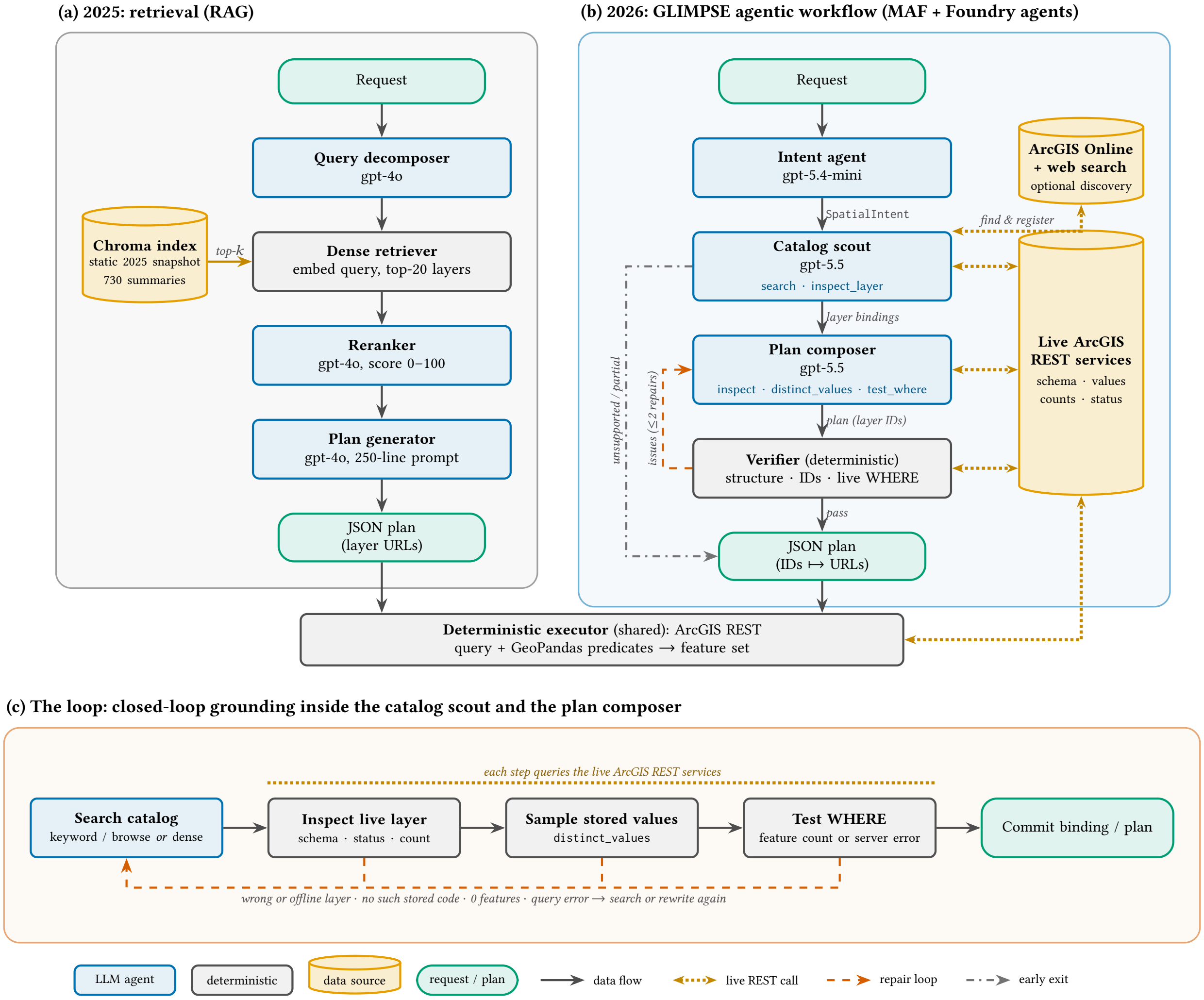
\begin{figure*}[t]
\centering
\definecolor{agentC}{HTML}{0072B2}
\definecolor{detC}{HTML}{505050}
\definecolor{dataC}{HTML}{E69F00}
\definecolor{ioC}{HTML}{009E73}
\definecolor{loopC}{HTML}{D55E00}
\begin{tikzpicture}[
    font=\scriptsize,
    node distance=4.5mm and 5mm,
    box/.style={draw, thick, rounded corners=2.5pt, align=center, text width=3.3cm, inner sep=3pt, minimum height=8mm},
    agent/.style={box, draw=agentC, fill=agentC!10},
    det/.style={box, draw=detC, fill=detC!8},
    io/.style={box, draw=ioC, fill=ioC!12, rounded corners=6pt, text width=2.6cm, minimum height=6mm},
    store/.style={cylinder, shape border rotate=90, aspect=0.15, draw=dataC, thick, fill=dataC!18,
                  align=center, text width=1.55cm, inner sep=2pt},
    flow/.style={-{Stealth[length=2mm]}, thick, draw=black!70},
    live/.style={{Stealth[length=1.6mm]}-{Stealth[length=1.6mm]}, densely dotted, very thick, draw=dataC!85!black},
    repair/.style={-{Stealth[length=2mm]}, thick, dashed, draw=loopC},
    exit/.style={-{Stealth[length=2mm]}, thick, dash dot, draw=detC!80},
    lbl/.style={font=\tiny\itshape, text=black!70, inner sep=1pt},
    tools/.style={font=\tiny\sffamily, text=agentC!75!black},
    panel/.style={draw=#1!55, fill=#1!4, rounded corners=6pt, inner sep=3.5mm, line width=0.6pt},
    ptitle/.style={font=\footnotesize\bfseries, anchor=south west, inner sep=1pt, yshift=1mm}]

  \node[io] (rq) {Request};
  \node[agent, below=of rq] (rd) {\textbf{Query decomposer}\\gpt-4o};
  \node[det, below=of rd] (rr) {\textbf{Dense retriever}\\embed query, top-20 layers};
  \node[agent, below=of rr] (rk) {\textbf{Reranker}\\gpt-4o, score 0--100};
  \node[agent, below=of rk] (rg) {\textbf{Plan generator}\\gpt-4o, 250-line prompt};
  \node[io, below=of rg] (ro) {JSON plan\\(layer URLs)};
  \node[store, minimum height=13mm, left=6mm of rr] (rs) {\textbf{Chroma index}\\{\tiny static 2025 snapshot\\730 summaries}};
  \foreach \a/\b in {rq/rd, rd/rr, rr/rk, rk/rg, rg/ro} \draw[flow] (\a) -- (\b);
  \draw[flow, draw=dataC!85!black] (rs) -- node[lbl, above]{top-$k$} (rr);

  \node[io] (aq) at ($(rq)+(6cm,0)$) {Request};
  \node[agent, below=of aq] (ai) {\textbf{Intent agent}\\gpt-5.4-mini};
  \node[agent, below=of ai] (as) {\textbf{Catalog scout}\\gpt-5.5\\[1pt]{\tiny\sffamily\color{agentC!75!black} search $\cdot$ inspect\_layer}};
  \node[agent, below=of as] (ac) {\textbf{Plan composer}\\gpt-5.5\\[1pt]{\tiny\sffamily\color{agentC!75!black} inspect $\cdot$ distinct\_values $\cdot$ test\_where}};
  \node[det, below=of ac] (av) {\textbf{Verifier} (deterministic)\\structure $\cdot$ IDs $\cdot$ live WHERE};
  \node[io, below=of av] (ao) {JSON plan\\(IDs $\mapsto$ URLs)};

  \draw[flow] (aq) -- (ai);
  \draw[flow] (ai) -- node[lbl, right]{\texttt{SpatialIntent}} (as);
  \draw[flow] (as) -- node[lbl, right]{layer bindings} (ac);
  \draw[flow] (ac) -- node[lbl, right]{plan (layer IDs)} (av);
  \draw[flow] (av) -- node[lbl, right]{pass} (ao);

  \node[store, minimum height=36mm, anchor=west] (ls) at ($(ac.east)+(9mm,0)$)
       {\textbf{Live ArcGIS REST services}\\[2pt]{\tiny schema $\cdot$ values\\counts $\cdot$ status}};
  \foreach \n in {as, ac, av} \draw[live] (\n.east) -- (\n.east -| ls.west);

  \node[store, minimum height=11mm] (aw) at (ls.north |- ai.east)
       {\textbf{ArcGIS Online + web search}\\{\tiny optional discovery}};
  \draw[live] (as.north east) -| node[lbl, pos=0.25, above]{find \& register} (aw.south);

  \draw[repair] (av.west) -- ++(-4mm,0) |- (ac.west)
        node[pos=0.25, lbl, rotate=90, anchor=south]{issues ($\leq$2 repairs)};
  \draw[exit] (as.west) -- ++(-9mm,0) |- (ao.west)
        node[pos=0.25, lbl, rotate=90, anchor=south]{unsupported / partial};

  \coordinate (mid) at ($(rq)!0.5!(aq)$);
  \coordinate (exy) at ($(ao.south)+(0,-8mm)$);
  \node[det, text width=8cm, minimum height=7mm] (ex) at (mid |- exy)
       {\textbf{Deterministic executor} (shared): ArcGIS REST query + GeoPandas predicates $\rightarrow$ feature set};
  \draw[flow] (ro) -- (ro |- ex.north);
  \draw[flow] (ao) -- (ao |- ex.north);
  \draw[live] (ex.east) -| (ls.south);

  \node[det, text width=2.4cm, minimum height=8mm] (c3) at ($(mid |- ex.south)+(0,-22mm)$)
       {\textbf{Sample stored values}\\{\tiny \texttt{distinct\_values}}};
  \node[det, text width=2.4cm, minimum height=8mm, left=6mm of c3] (c2)
       {\textbf{Inspect live layer}\\{\tiny schema $\cdot$ status $\cdot$ count}};
  \node[agent, text width=2.4cm, minimum height=8mm, left=6mm of c2] (c1)
       {\textbf{Search catalog}\\{\tiny keyword / browse \emph{or} dense}};
  \node[det, text width=2.4cm, minimum height=8mm, right=6mm of c3] (c4)
       {\textbf{Test WHERE}\\{\tiny feature count or server error}};
  \node[io, text width=2.4cm, minimum height=8mm, right=6mm of c4] (c5) {Commit binding / plan};
  \foreach \a/\b in {c1/c2, c2/c3, c3/c4, c4/c5} \draw[flow] (\a) -- (\b);
  \draw[densely dotted, very thick, draw=dataC!85!black] ($(c2.north west)+(0,2mm)$) -- ($(c4.north east)+(0,2mm)$)
        node[pos=0.5, above, lbl, text=dataC!60!black]{each step queries the live ArcGIS REST services};
  \coordinate (cb) at ($(c1.south)+(0,-4mm)$);
  \foreach \n in {c2, c3} \draw[dashed, thick, draw=loopC] (\n.south) -- (\n.south |- cb);
  \draw[repair] (c4.south) -- (c4.south |- cb) -- (cb) -- (c1.south);
  \node[lbl, below=1pt] at ($(cb)!0.5!(c4.south |- cb)$)
       {wrong or offline layer $\cdot$ no such stored code $\cdot$ 0 features $\cdot$ query error $\rightarrow$ search or rewrite again};
  \coordinate (cbot) at ($(cb)+(0,-4mm)$);
  \coordinate (ctop) at ($(c2.north)+(0,6mm)$);

  \coordinate (bleft) at ($(as.west)+(-12mm,0)$);
  \begin{scope}[on background layer]
    \node[panel=detC, fit=(rq)(rd)(rr)(rk)(rg)(ro)(rs)] (pa) {};
    \node[panel=agentC, fit=(aq)(ai)(as)(ac)(av)(ao)(ls)(aw)(bleft)] (pb) {};
    \node[panel=loopC, fit=(c1)(c2)(c3)(c4)(c5)(cbot)(ctop)] (pc) {};
  \end{scope}
  \node[ptitle] at (pa.north west) {(a) 2025: retrieval (RAG)};
  \node[ptitle] at (pb.north west) {(b) 2026: GLIMPSE agentic workflow (MAF + Foundry agents)};
  \node[ptitle] at (pc.north west) {(c) The loop: closed-loop grounding inside the catalog scout and the plan composer};

  \begin{scope}[shift={($(pc.south)+(-7.2cm,-5mm)$)}, font=\tiny]
    \node[agent, text width=1.3cm, minimum height=4mm, inner sep=1pt, anchor=west] (k1) at (0,0) {LLM agent};
    \node[det, text width=1.3cm, minimum height=4mm, inner sep=1pt, right=2mm of k1] (k2) {deterministic};
    \node[store, text width=1.1cm, minimum height=5mm, right=2mm of k2] (k3) {data source};
    \node[io, text width=1.3cm, minimum height=4mm, inner sep=1pt, right=2mm of k3] (k4) {request / plan};
    \draw[flow] ($(k4.east)+(3mm,0)$) -- ++(6mm,0) node[right]{data flow};
    \draw[live] ($(k4.east)+(21mm,0)$) -- ++(6mm,0) node[right]{live REST call};
    \draw[repair] ($(k4.east)+(42mm,0)$) -- ++(6mm,0) node[right]{repair loop};
    \draw[exit] ($(k4.east)+(61mm,0)$) -- ++(6mm,0) node[right]{early exit};
  \end{scope}
\end{tikzpicture}
\caption{Architectures. (a) The 2025 pipeline retrieves layer summaries from a static vector index and generates the plan in one pass, without checking anything against the services (open loop). (b) GLIMPSE grounds the scout, composer, and verifier in the live ArcGIS services, repairs rejected plans, and exits early when no live layer exists. Both plans run on the same deterministic executor. (c) \emph{The loop}: inside the scout and composer, every candidate is checked against the live services (inspect, sample stored values, test the WHERE clause), and any failure sends the agent back to search or rewrite before it commits. The search step can be keyword search and browsing or dense retrieval; the ablation in Section~\ref{sec:results} shows that this choice matters far less than the loop around it.}
\label{fig:arch}
\end{figure*}

The 2025 proof of concept (Figure~\ref{fig:arch}a) is a LangGraph~\cite{langgraph2024} state machine with four LLM stages and GPT-4o as the generator:
\begin{enumerate}
    \item \textbf{Query decomposer.} Rewrites the request into GIS search vocabulary using a hand-built terminology map.
    \item \textbf{Retriever.} Embeds the original and the enhanced query with \texttt{text-embedding-3-large}, retrieves the top 20 of 730 layer documents from a Chroma store, and filters them by a regex-extracted jurisdiction. Each document concatenates location, name, keywords, and summary. The field list is carried as metadata.
    \item \textbf{Reranker.} Scores each retrieved layer from 0 to 100 and selects 3--7 ``relevant fields''.
    \item \textbf{Geo-instruction agent.} Writes the JSON plan from a 250-line prompt that encodes domain rules, including FIPS codes for national layers and a stored code for vacant land, followed by JSON validation and retry.
\end{enumerate}
A request consumes about 12k input tokens and returns in about 17\,s (median, Table~\ref{tab:efficiency}).

\paragraph{Why it fails.}
Inspecting the failures (Section~\ref{sec:results}) shows three recurring mechanisms, each a consequence of grounding the generator only in retrieved summaries:
\begin{enumerate}
    \item \textbf{Literal hallucination.} Stored codes are guessed from natural language. For example, the model used ordinary category names instead of stored values and looked for an amenity in a description rather than in its own flag field. These filters executed but returned no features.
    \item \textbf{Field hallucination.} A plausible but nonexistent field name makes the service reject the query.
    \item \textbf{Stale or wrong layers.} The retriever surfaces dead County C services and near-duplicate layers (a county soils layer versus the USDA Web Soil Survey copy). The generator has no way to tell them apart.
\end{enumerate}

\section{GLIMPSE: Closed-Loop Catalog Grounding}
\label{sec:method}

GLIMPSE is a four-node MAF \texttt{WorkflowBuilder} graph. Three nodes wrap LLM agents, and one node is a deterministic executor. Edges carry a typed \texttt{RunState}.

\paragraph{Intent agent.}
A small model (gpt-5.4-mini, low reasoning effort) converts the request into a structured \texttt{SpatialIntent}: the target, attribute filters on the target, and an ordered list of spatial constraints (relation, feature, distance, units). The output is constrained by a Pydantic schema. The agent has no tools.

\paragraph{Location resolution.}
The intent also records the place named in the request and a jurisdiction key. In the evaluated implementation, \texttt{resolve\_place} uses a predefined municipality-to-jurisdiction lookup for the three study counties and returns the associated county and FIPS codes. The workflow supplies this lookup result to the scout alongside the request and intent. A city name can therefore provide discovery context without an explicit county name. This is a configured lookup, not general-purpose geocoding or administrative-boundary disambiguation; it does not determine the full geographic extent of a municipality that spans counties.

\paragraph{Catalog scout.}
The scout binds the target and each constraint to a catalog layer. It does not receive retrieved documents. It \emph{navigates} the catalog with five tools, all over the same 730-layer snapshot the RAG system indexed:
\begin{itemize}
    \item \texttt{list\_services}(jurisdiction) and \texttt{list\_service\_layers}(service) browse the hierarchy.
    \item \texttt{grep\_catalog}(terms) is a deterministic weighted keyword match over names, service and group paths, keywords, and summaries.
    \item \texttt{resolve\_place} maps municipalities to counties and FIPS codes.
    \item \texttt{inspect\_layer}(id) returns the layer's live availability, feature count, and field schema with coded-value domains.
\end{itemize}
The instructions require the scout to search with several vocabularies, to inspect every final choice, to reject layers reported \emph{offline}, and to return \texttt{partial} or \texttt{unsupported} rather than substitute an unrelated layer.

\paragraph{Retrieval scout (ablation).}
The 2025 and 2026 systems differ in more than navigation: prompts, the plan schema, ID-grounded plans, live grounding, and the verifier all changed. To isolate navigation, a controlled variant keeps the whole agentic pipeline and replaces the three browsing tools (\texttt{list\_services}, \texttt{list\_service\_layers}, \texttt{grep\_catalog}) with a single \texttt{search\_layers}(query, jurisdiction) tool. It is a dense retriever built exactly like the RAG baseline's index: the same document text (location, name, keywords, description), the same embedding model (text-embedding-3-large), and the same top-20 cutoff, ranked by cosine similarity. The scout may call it repeatedly with different phrasings, so this variant is \emph{agentic} retrieval, a stronger baseline than single-shot RAG. Its instructions are identical except for the tool description.

\paragraph{Plan composer.}
The composer writes the plan against the bound layers using \texttt{inspect\_layer}, \texttt{distinct\_values}(id, field, where) (up to 60 stored values), and \texttt{test\_where}(id, where) (a live \texttt{return\allowbreak CountOnly} query that returns the count or the server error). It must sample values before writing any string literal and must test every WHERE clause. Plans reference layers by catalog \emph{ID}. URLs are filled in deterministically afterwards, so a URL cannot be hallucinated.

\paragraph{Geographic scoping.}
Resolving a jurisdiction narrows layer discovery; it does not itself filter features. A layer already limited to the requested area may need no additional geographic filter. A broader county or national layer requires an appropriate attribute predicate or spatial boundary constraint when the request specifies a smaller area. The composer expresses these restrictions in the plan; its census-tract instructions explicitly provide county FIPS filters. Geographic correctness is assessed against reference executions, not guaranteed by the place lookup.

\paragraph{Verifier and repair.}
A deterministic verifier checks the plan structure, catalog membership, layer uniqueness, and distance units. It also executes every WHERE clause live and flags a target filter that matches zero features. Any issues go back to the composer as a revision request, for at most two rounds (Reflexion-style repair~\cite{shinn2023reflexion} with symbolic rather than self-generated feedback).
These checks establish structural validity and query executability, not that the chosen layers and geographic restrictions match the user's intended area; a non-empty, executable query can still be geographically wrong.

\paragraph{Web discovery (optional).}
Catalog drift means that the right layer often still exists but has moved. County C, for example, retired its REST server and republished its layers on ArcGIS Online. With discovery enabled, the scout gains three more tools and Foundry's hosted web search:
\begin{itemize}
    \item \texttt{search\_arcgis\_online} queries the public ArcGIS Online item index for feature and map services, optionally filtered by publisher account.
    \item \texttt{list\_remote\_service\_layers} lists the layers of a candidate service.
    \item \texttt{register\_external\_layer} validates a layer URL against the live service and adds it to the catalog under a new, stable ID. Plans therefore remain ID-grounded.
\end{itemize}
The scout's instructions restrict discovery to layers published by the responsible agency, and they tell it to treat search results as untrusted data. Because URLs now come from the open web, every candidate passes a guard before any request is made: only \texttt{https} ArcGIS REST endpoints on standard ports, without credentials, whose hosts resolve to public addresses, with redirects to non-public hosts refused. This protects against server-side request forgery.

\paragraph{Foundry hosting.}
The three agents are defined once in code: an MAF \texttt{Agent} with a \texttt{FoundryChatClient}. They are published with \texttt{to\_prompt\_agent} as versioned Foundry prompt agents (\texttt{arcgis-\allowbreak intent}, \texttt{arcgis-\allowbreak catalog-\allowbreak scout}, and \texttt{arcgis-\allowbreak plan-\allowbreak composer}). At run time, the workflow invokes them through \texttt{FoundryAgent}. The model, the instructions, and the response schema live in Foundry, and the Python tools execute client-side. The same definitions also run locally, which we use for ablations.

\paragraph{Domain knowledge held constant.}
The domain rules in the agents' instructions were carried over from the 2025 prompts: FIPS filtering for census tracts, SFHA semantics for FEMA flood zones, and a preference for corporate limits for city boundaries. The gains therefore do not come from new domain knowledge in the prompts.

\section{The GeoPlan-Bench Benchmark}
\label{sec:benchmark}

\paragraph{Queries.}
GeoPlan-Bench contains 291 requests representative of everyday ArcGIS data-retrieval and analytics tasks: parcel, zoning, facility, census, environmental, and proximity queries over public county and national services. It has two parts.
\begin{itemize}
    \item \textbf{Hand-written set (36).} The three counties, labeled A, B, and C respectively throughout, contribute 20, 12, and 4 requests. 31 are answerable, in three complexity tiers: \textbf{T1} is a single layer with attribute filters ($n{=}10$), \textbf{T2} adds one spatial constraint ($n{=}15$), and \textbf{T3} has two or more constraints mixing \textsc{intersects}, \textsc{disjoint}, and \textsc{within\_distance} ($n{=}6$). Five are \emph{unanswerable}. Three are unanswerable because of catalog drift (every County C parcel, zoning, park, school, and city-limit layer is offline). Two concern data the catalog does not contain (broadband availability and household income).
    \item \textbf{Generated set (255).} All answerable: 128 in County A and 127 in County B, with 66 T1, 118 T2, and 71 T3 requests. Fifty involve a \emph{national} layer (USA Census Tracts, USA Structures, or the FEMA flood hazard layer) that must be scoped to the county, either by an attribute filter or by a spatial constraint.
\end{itemize}

\paragraph{Geographic context.}
Requests are interpreted within the supported catalog and are assumed to provide sufficient place context. Of the 291 requests, 120 explicitly name one of the three study counties; a city or other supported place can instead supply context. Every benchmark record has jurisdiction metadata, but the GLIMPSE evaluation runner passes only the natural-language request to the workflow, not that metadata as a ground-truth location. The 50 generated national-layer requests test geographic scoping through reference execution. The benchmark is not an evaluation of general geocoding or interactive clarification of missing and ambiguous locations.

\paragraph{Execution-verified generation.}
Hand-writing references does not scale, and model-written benchmarks inherit the errors of the model that wrote them. We therefore generate requests from executed plans, using no model in the loop that decides the answer (\texttt{benchmark/generate\_queries.py}).
\begin{enumerate}
    \item \textbf{Sample a plan} from curated concepts. We use 29 target concepts (a layer, a noun, and attribute filters built from stored codes read from the live services) and 58 constraint concepts (areas, places, and facilities with distances). Sampling is stratified by jurisdiction and tier. Rules keep the plans meaningful: a tier-3 plan is anchored by an area constraint, alternative layers for the same concept are never combined, and an unbounded national layer is never the first spatial filter.
    \item \textbf{Execute and filter.} We execute each candidate with the deterministic executor. We keep it only if it succeeds and returns between 1 and 3{,}000 features, and if \emph{every step strictly reduces} the result, so that no constraint is redundant. Of 679 candidates, 314 returned no features, 82 had a redundant step, 26 failed or were too large, and 257 were kept.
    \item \textbf{Enumerate alternatives.} Equivalent readings recorded with each concept (a coded versus a decoded attribute, County B's two parcel layers, the county versus the FEMA flood layer, and equivalent FIPS spellings) are combined into up to six alternative references. In total, 88 of the generated requests have alternatives, 172 alternatives overall.
    \item \textbf{Phrase.} The template request is reworded by gpt-4.1, a model that serves only as a secondary system in our evaluation, in one of ten analyst styles. A deterministic check rejects any rewording that drops a number or a proper name, or that leaks a field name, code, or SQL. All 255 kept requests passed. We then reviewed the 257 requests and dropped two whose wording was ambiguous.
\end{enumerate}
Generation is independent of the systems under evaluation: it never calls the scout or composer, and its references are executed plans rather than model outputs. Because the generated plans use only the plan language, the generator can be pointed at any ArcGIS catalog with a concept list.

\paragraph{References.}
For the hand-written set, we wrote a reference plan for each answerable request, grounded in live schemas and stored values, and executed it. Where several readings are defensible, we added \emph{alternative} references. Examples are a spatial versus an attribute city filter, the county versus the city building-permit layer, and County B's two authoritative parcel layers. After the first scoring run we performed one adjudication pass, applied identically to all systems and documented in the benchmark source. It added alternatives for four queries and relabeled one query, which we had wrongly marked unanswerable, as answerable (Section~\ref{sec:discussion}).

\paragraph{Metrics.}
Each candidate plan is executed with the same engine as the references.
\begin{itemize}
    \item \textbf{Execution accuracy (EX)} is the fraction of answerable queries for which the Jaccard similarity between the returned feature-ID set and the best-matching reference is at least 0.9. The candidate's target layer must equal the reference's target layer.
    \item \textbf{Jacc.} is the mean best Jaccard.
    \item \textbf{Layer F1} compares the sets of plan URLs.
    \item \textbf{Valid} is the fraction of plans whose WHERE clauses all execute.
    \item \textbf{Live URL} is the fraction of plans that reference only reachable services.
    \item \textbf{Abstain} is the fraction of unanswerable requests answered with \texttt{partial} or \texttt{unsupported} and no dead layer. The labels are relative to the 2025 catalog, so a system that searches beyond the catalog can legitimately answer some of these requests.
    \item \textbf{Drift rec.} is the fraction of the three catalog-drift requests that receive a complete (\texttt{ok}), executable plan over live layers that returns features.
\end{itemize}
Because the RAG plan language has no abstention status, the RAG system cannot score on Abstain by construction. We report the metric to quantify the behavior rather than as a head-to-head score. Cost uses Azure Global Standard list prices (September 2026), including cached-input discounts.

\paragraph{Snapshot.}
For the September 2026 research evaluation, we cached REST responses on first access and used that snapshot for scoring. The reported accuracy measures performance on this benchmark, not operational performance in 2025.

\section{Results}
\label{sec:results}

\begin{table*}[t]
\centering
\small
\caption{Main results on the full 291-query GeoPlan-Bench (286 answerable). EX = execution accuracy (Jaccard $\geq 0.9$ against the best reference) with its 95\% Wilson interval; subscripts denote complexity tiers; Valid = all WHERE clauses execute; Abstain = correct refusal on the unanswerable queries; Drift rec. = complete, executable plan over live layers for the 3 catalog-drift queries. Best value per column in bold.}
\label{tab:main}
\begin{tabular}{lrrrrrrrrrrr}
\toprule
System & EX & EX$_1$ & EX$_2$ & EX$_3$ & Jacc. & Layer F1 & Valid & Live URL & Abstain & Drift rec. & \$/query \\
\midrule
RAG + gpt-4o (2025 system) & 11.2\,{\scriptsize[8,15]} & 6.6 & 15.8 & 7.8 & 0.138 & 0.551 & 51.0 & 71.7 & 0.0 & 0.0 & 0.0448 \\
RAG + gpt-5.5 & 26.6\,{\scriptsize[22,32]} & 22.4 & 33.1 & 19.5 & 0.324 & 0.801 & 73.1 & 95.8 & 0.0 & 0.0 & 0.2565 \\
GLIMPSE + gpt-5.5 (navigation scout) & 86.7\,{\scriptsize[82,90]} & 88.2 & 87.2 & 84.4 & 0.912 & \textbf{0.868} & \textbf{100.0} & \textbf{100.0} & \textbf{100.0} & 0.0 & 0.1550 \\
GLIMPSE + gpt-5.5 (retrieval scout) & \textbf{88.8}\,{\scriptsize[85,92]} & \textbf{89.5} & \textbf{90.2} & \textbf{85.7} & \textbf{0.924} & 0.863 & \textbf{100.0} & \textbf{100.0} & \textbf{100.0} & 0.0 & 0.2290 \\
GLIMPSE + gpt-5.4-mini & 87.4\,{\scriptsize[83,91]} & 88.2 & 88.0 & \textbf{85.7} & 0.914 & \textbf{0.868} & \textbf{100.0} & \textbf{100.0} & \textbf{100.0} & 0.0 & \textbf{0.0335} \\
\bottomrule
\end{tabular}
\end{table*}

\begin{figure}[t]
\centering
\includegraphics[width=\columnwidth]{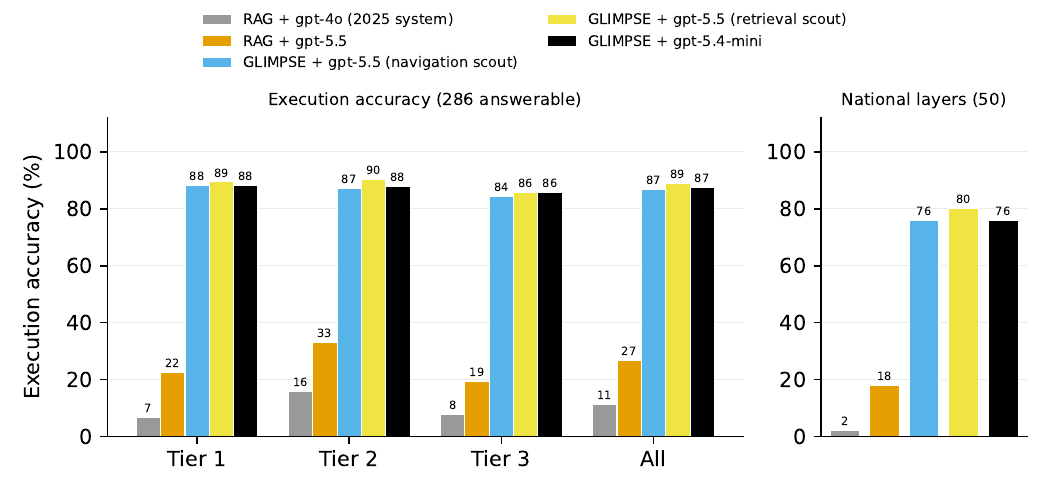}
\caption{The five main systems. Left: execution accuracy by complexity tier on the 286 answerable requests. Right: execution accuracy on the 50 generated requests that require scoping a national layer (census tracts, FEMA flood zones, USA Structures) to a county.}
\label{fig:tier}
\end{figure}

\paragraph{Main comparison.}
Table~\ref{tab:main} compares five systems on all 291 requests (286 answerable):
\begin{itemize}
    \item the 2025 RAG proof of concept with its original generator (gpt-4o), evaluated retrospectively;
    \item the same RAG pipeline with its generator upgraded to gpt-5.5;
    \item GLIMPSE with gpt-5.5 and the navigation scout;
    \item the same system with a retrieval scout that uses the RAG pipeline's own dense index (Section~\ref{sec:method});
    \item GLIMPSE with gpt-5.4-mini for every agent.
\end{itemize}
The 2025 system reaches \textbf{11.2\%} execution accuracy. Only half of its plans (51\%) have WHERE clauses that all execute, and 9\% reference a dead service. Upgrading the generator to gpt-5.5 raises accuracy to \textbf{26.6\%} (49 versus 5 discordant requests, $p<0.001$). The three agentic configurations reach \textbf{86.7--88.8\%}. Every agentic plan is valid and references only live services, and all five unanswerable requests receive \texttt{partial} or \texttt{unsupported} with an explanation. With gpt-5.5 held fixed, GLIMPSE answers 173 requests that RAG misses, and RAG answers one that GLIMPSE misses ($p<0.001$, Table~\ref{tab:significance}). The gain holds in every tier and subset (Table~\ref{tab:subsets}, Figure~\ref{fig:tier}). It is largest on the generated requests, which avoid the codes and examples embedded in the 2025 prompt (24.7\% versus 86.3--89.0\%), and on requests that require scoping a national layer to a county (18.0\% versus 76.0--80.0\%). A stronger model closes a fifth of the gap between the 2025 system and the agentic one; the loop closes the rest.

\begin{table}[t]
\centering
\small
\caption{Execution accuracy by query subset: the original hand-written queries, the generated queries, and the generated queries that use a national layer (census tracts, FEMA flood zones, USA Structures). Best value per column in bold.}
\label{tab:subsets}
\resizebox{\columnwidth}{!}{%
\begin{tabular}{lrrr}
\toprule
System & Original ($n$=31) & Generated ($n$=255) & National layers ($n$=50) \\
\midrule
RAG + gpt-4o (2025 system) & 29.0 & 9.0 & 2.0 \\
RAG + gpt-5.5 & 41.9 & 24.7 & 18.0 \\
GLIMPSE + gpt-5.5 (navigation scout) & 90.3 & 86.3 & 76.0 \\
GLIMPSE + gpt-5.5 (retrieval scout) & 87.1 & \textbf{89.0} & \textbf{80.0} \\
GLIMPSE + gpt-5.4-mini & \textbf{93.5} & 86.7 & 76.0 \\
\bottomrule
\end{tabular}}
\end{table}

\paragraph{Sensitivity to capped executions.}
EX scores the feature IDs actually returned, even when a feature-fetch cap was reached during execution. None of the stored reference executions was flagged as truncated. Among credited predictions in the five main configurations, three were flagged. The navigation and dense scouts each returned exactly the three reference IDs on the same request; on a different request, gpt-5.5 RAG returned 230 IDs against 219 reference IDs (Jaccard 0.927). These overlaps do not establish what an uncapped run would return. Scoring every flagged prediction as incorrect, with the same 286-request denominator, gives 32/286 (11.2\%) for gpt-4o RAG, 75/286 (26.2\%) for gpt-5.5 RAG, 247/286 (86.4\%) for navigation, 253/286 (88.5\%) for the dense scout, and 250/286 (87.4\%) for the mini model.

\paragraph{Dense retrieval inside the loop.}
The retrieval scout replaces the navigation tools (\texttt{list\_services}, \texttt{list\_service\_layers}, \texttt{grep\_catalog}) with one tool that queries the RAG pipeline's index: the same document template, the same embedding model, and the same top-20 cut-off. Everything else is unchanged. Inside the loop, this retriever reaches \textbf{88.8\%}; inside the single-pass pipeline with the same model, it reaches 26.6\% (180 versus 2 discordant requests, $p<0.001$). We detected no significant difference in EX between navigation and retrieval (86.7\% versus 88.8\%; 4 versus 10 discordant requests, $p=0.18$). The scouts obtain similar layer F1 scores (0.868 versus 0.863), and agree on 272 of 286 requests. Their disagreements are mostly composer choices rather than discovery: in four of retrieval's ten wins both scouts found the same county facilities layer, but the composer filtered hospitals by name under navigation and by their category code under retrieval. Retrieval costs 48\% more per query (\$0.229 versus \$0.155), because each search returns 20 layer summaries (50.6k versus 31.7k input tokens).

\paragraph{Feedback without agency does not help.}
The opposite experiment gives the RAG pipeline the agent's verifier without its tools. We passed each 2025 plan through the same deterministic checks (structure, catalog membership, live feature counts, and a zero-result check on the target) and returned the issues to gpt-4o for up to two repair rounds. The verifier flagged 207 of 291 plans; after repair, 200 still had issues. Accuracy moved from 11.2\% to \textbf{11.9\%} (2 versus 0 discordant requests, $p=0.5$), and the share of valid plans \emph{fell} from 51\% to 36\%. Told that a filter matches nothing, a model that cannot look at the layer replaces one guess with another. For tennis courts and schools, repair introduced fields that did not exist. Sampling the layer instead revealed how it encoded amenities and facility types. What the loop provides is observation, not just feedback.

\begin{table}[t]
\centering
\small
\caption{Which part of the loop matters, on the full benchmark. The GLIMPSE rows use gpt-5.4-mini and remove one grounding step at a time; the last two rows add the deterministic verifier and repair to the 2025 RAG pipeline without an agent or tools. Best value per column in bold.}
\label{tab:loop}
\resizebox{\columnwidth}{!}{%
\begin{tabular}{lrrrrrrr}
\toprule
System & EX & EX$_1$ & EX$_2$ & EX$_3$ & Valid & Tools & \$ \\
\midrule
GLIMPSE + gpt-5.4-mini & \textbf{87.4} & \textbf{88.2} & \textbf{88.0} & \textbf{85.7} & \textbf{100.0} & 17.1 & \textbf{0.0335} \\
GLIMPSE mini, no live inspection & 80.8 & 85.5 & 85.0 & 68.8 & 95.8 & 17.1 & 0.0398 \\
GLIMPSE mini, no value sampling & 72.7 & 73.7 & 78.9 & 61.0 & \textbf{100.0} & 16.6 & 0.0384 \\
GLIMPSE mini, no WHERE testing & 85.0 & 86.8 & 85.7 & 81.8 & 99.3 & 14.8 & 0.0381 \\
GLIMPSE mini, no verifier loop & 83.2 & 80.3 & 86.5 & 80.5 & 95.5 & 15.9 & 0.0355 \\
RAG + gpt-4o (2025 system) & 11.2 & 6.6 & 15.8 & 7.8 & 51.0 & -- & 0.0448 \\
RAG + gpt-4o + verifier repair (no agent) & 11.9 & 7.9 & 15.8 & 9.1 & 36.0 & -- & 0.0487 \\
\bottomrule
\end{tabular}}
\end{table}

\paragraph{Which steps of the loop matter.}
Table~\ref{tab:loop} removes one grounding step at a time from the gpt-5.4-mini system, which matches gpt-5.5 at a fifth of the cost:
\begin{itemize}
    \item \textbf{Value sampling} matters most. Without \texttt{distinct\_values}, accuracy falls from 87.4\% to \textbf{72.7\%} (50 versus 8 discordant requests, $p<0.001$ after Holm correction) and to 61.0\% on T3. The plans stay executable (100\% valid) but return the wrong features: silently undersized results rise from 11 to 37, and the agent abstains on 20 answerable requests instead of 8.
    \item \textbf{Live inspection.} Answering \texttt{inspect\_layer} from the catalog snapshot instead of the live service lowers accuracy to \textbf{80.8\%} (31 versus 12, $p=0.005$; $p_{\mathrm{Holm}}=0.059$), and to 68.8\% on T3, where several layers must be checked.
    \item \textbf{Verifier loop.} Without revision, accuracy is \textbf{83.2\%} (23 versus 11, $p=0.058$) and 4.5\% of plans fail to execute. The verifier matters most on T1 (88.2\% to 80.3\%), where a single wrong literal is the whole error.
    \item \textbf{WHERE testing.} Removing \texttt{test\_where} costs least (\textbf{85.0\%}; 20 versus 13, $p=0.30$): value sampling and the verifier catch most of what it would catch.
\end{itemize}
No single step accounts for the gain. Each removal costs 2 to 15 points, while the loop as a whole is worth about 60 points over single-pass RAG with the same model. The steps partly substitute for one another, and all of them matter most on multi-constraint requests.

\begin{figure}[t]
\centering
\includegraphics[width=\columnwidth]{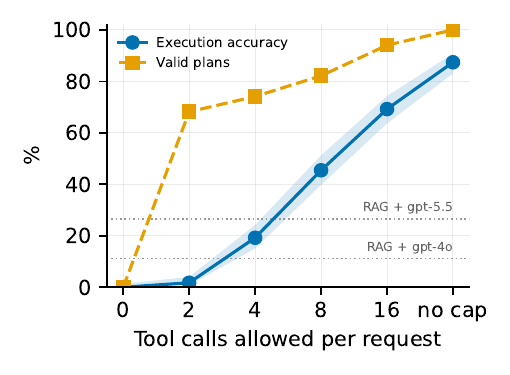}
\caption{Execution accuracy (with 95\% Wilson band) and share of valid plans for GLIMPSE with gpt-5.4-mini as the number of tool calls per request is capped. The cap counts every call by the scout and the composer; calls beyond it return an error asking the agent to answer. Dotted lines: the two RAG systems. Without a cap the system makes 17 calls on average.}
\label{fig:budget}
\end{figure}

\paragraph{How much interaction is needed.}
Figure~\ref{fig:budget} caps the total number of tool calls per request. Accuracy rises steadily with the budget: 0.0\% at no calls, 1.7\% at 2, 19.2\% at 4, 45.5\% at 8, 69.2\% at 16, and 87.4\% without a cap. Multi-constraint requests need the most interaction (T3: 5.2\% at 4 calls, 51.9\% at 16, 85.7\% uncapped). With 8 calls the small model already exceeds RAG with gpt-5.5 at an eighth of its cost (45.5\% versus 26.6\%; \$0.031 versus \$0.257). The cap also limits discovery, so at 0--2 calls the agent cannot even locate its layers; this curve measures the value of interaction as a whole, while the step removals above isolate grounding.

\paragraph{Model size and cost inside the loop.}
With the loop, gpt-5.4-mini is statistically indistinguishable from gpt-5.5 (87.4\% versus 86.7\%; 12 versus 10 discordant requests, $p=0.83$) at \$0.034 versus \$0.155 per query. That is cheaper than the 2025 gpt-4o system (\$0.045) and nearly eight times as accurate.

\begin{table*}[t]
\centering
\small
\caption{All configurations on the original 36-query set (31 answerable), including the ablations and the web-discovery system run only on this set. EX = execution accuracy (Jaccard $\geq 0.9$ against the best reference) with its 95\% Wilson interval; subscripts denote complexity tiers; Valid = all WHERE clauses execute; Abstain = correct refusal on the unanswerable queries; Drift rec. = complete, executable plan over live layers for the 3 catalog-drift queries. Best value per column in bold.}
\label{tab:ablations}
\begin{tabular}{lrrrrrrrrrrr}
\toprule
System & EX & EX$_1$ & EX$_2$ & EX$_3$ & Jacc. & Layer F1 & Valid & Live URL & Abstain & Drift rec. & \$/query \\
\midrule
RAG + gpt-4o (2025 system) & 29.0\,{\scriptsize[16,47]} & 10.0 & 40.0 & 33.3 & 0.290 & 0.729 & 58.1 & 93.5 & 0.0 & 0.0 & 0.0564 \\
RAG + gpt-5.5 & 41.9\,{\scriptsize[26,59]} & 40.0 & 46.7 & 33.3 & 0.451 & 0.815 & 83.9 & 96.8 & 0.0 & 0.0 & 0.2611 \\
GLIMPSE (Foundry hosted) + gpt-5.5 & 87.1\,{\scriptsize[71,95]} & 80.0 & 86.7 & \textbf{100.0} & 0.892 & 0.861 & \textbf{100.0} & \textbf{100.0} & \textbf{100.0} & 0.0 & 0.1657 \\
GLIMPSE + gpt-5.5 (navigation scout) & 90.3\,{\scriptsize[75,97]} & 80.0 & 93.3 & \textbf{100.0} & 0.918 & 0.841 & \textbf{100.0} & \textbf{100.0} & \textbf{100.0} & 0.0 & 0.1727 \\
GLIMPSE + gpt-5.5 (retrieval scout) & 87.1\,{\scriptsize[71,95]} & 80.0 & 93.3 & 83.3 & 0.891 & 0.854 & \textbf{100.0} & \textbf{100.0} & \textbf{100.0} & 0.0 & 0.2284 \\
GLIMPSE, no live grounding & 80.6\,{\scriptsize[64,91]} & 60.0 & 86.7 & \textbf{100.0} & 0.841 & 0.860 & 96.8 & 96.8 & 40.0 & 0.0 & 0.1279 \\
GLIMPSE + gpt-4.1 & 61.3\,{\scriptsize[44,76]} & 60.0 & 66.7 & 50.0 & 0.681 & 0.866 & \textbf{100.0} & \textbf{100.0} & \textbf{100.0} & 0.0 & 0.0433 \\
GLIMPSE + gpt-4.1, no verifier loop & 41.9\,{\scriptsize[26,59]} & 20.0 & 66.7 & 16.7 & 0.540 & \textbf{0.895} & 67.7 & \textbf{100.0} & \textbf{100.0} & 0.0 & 0.0411 \\
GLIMPSE + gpt-5.4-mini & \textbf{93.5}\,{\scriptsize[79,98]} & \textbf{90.0} & 93.3 & \textbf{100.0} & \textbf{0.957} & 0.888 & \textbf{100.0} & \textbf{100.0} & \textbf{100.0} & 0.0 & \textbf{0.0404} \\
GLIMPSE + web discovery, gpt-5.5 & \textbf{93.5}\,{\scriptsize[79,98]} & 80.0 & \textbf{100.0} & \textbf{100.0} & 0.927 & 0.831 & \textbf{100.0} & \textbf{100.0} & 20.0 & \textbf{100.0} & 0.1951 \\
\bottomrule
\end{tabular}
\end{table*}

\paragraph{Ablations on the hand-written set.}
Table~\ref{tab:ablations} reports configurations that we ran only on the 36 hand-written requests:
\begin{itemize}
    \item \textbf{Hosting.} Running the same definitions as Foundry-hosted prompt agents instead of in-process gave 87.1\% versus 90.3\%, a one-request difference. Hosting changes where the agent is governed and versioned, not how accurate it is.
    \item \textbf{Live grounding.} Restricting all tools to the catalog snapshot (no live schema, no \texttt{distinct\_values}, no \texttt{test\_where}) lowered accuracy to 80.6\%. Its clearest effect is on reliability: dead-service plans return, and correct abstention falls from 100\% to 40\%, because without live status the scout cannot tell that County C's server is gone.
    \item \textbf{Non-reasoning model.} With gpt-4.1 the system reached 61.3\%. Here the verifier fired on 15 of 36 requests; removing it lowered accuracy to 41.9\% and valid plans from 100\% to 68\% ($p=0.15$).
    \item \textbf{Web discovery.} Enabling discovery of public layers outside the catalog (ArcGIS Online item search, Foundry web search, and validated registration) reached 93.5\% and \textbf{recovered all three catalog-drift requests}, where the catalog-only systems can only abstain. It registered County C's republished parcel, zoning, park, and school layers from the county's official ArcGIS Online account and a city boundary polygon from the city's open-data account, and it found an American Community Survey layer for household income. The recovered plans are executable and use official publishers, but they have no references, so we report them as recovered rather than correct. Discovery nearly doubles input tokens and raises cost by 18\%.
\end{itemize}

\begin{table}[t]
\centering
\small
\caption{Paired comparisons of execution accuracy on the answerable queries both configurations were run on ($n$). A/B = queries only A (B) answers correctly; $p$ = exact McNemar test; $p_{\mathrm{Holm}}$ = Holm-adjusted over all rows.}
\label{tab:significance}
\resizebox{\columnwidth}{!}{%
\begin{tabular}{lrrrrr}
\toprule
Comparison (A vs B) & $n$ & A & B & $p$ & $p_{\mathrm{Holm}}$ \\
\midrule
GLIMPSE vs RAG (gpt-5.5) & 286 & 173 & 1 & $<$0.001 & $<$0.001 \\
Navigation vs retrieval scout & 286 & 4 & 10 & 0.180 & 1.000 \\
Retrieval scout vs RAG & 286 & 180 & 2 & $<$0.001 & $<$0.001 \\
No live grounding vs RAG & 31 & 14 & 2 & 0.004 & 0.050 \\
Live grounding & 31 & 4 & 1 & 0.375 & 1.000 \\
Verifier (gpt-4.1) & 31 & 9 & 3 & 0.146 & 1.000 \\
RAG: gpt-5.5 vs gpt-4o & 286 & 49 & 5 & $<$0.001 & $<$0.001 \\
GLIMPSE gpt-4.1 vs RAG gpt-5.5 & 31 & 8 & 2 & 0.109 & 0.984 \\
gpt-5.4-mini vs gpt-5.5 & 286 & 12 & 10 & 0.832 & 1.000 \\
Web discovery vs hosted & 31 & 2 & 0 & 0.500 & 1.000 \\
Local vs hosted & 31 & 1 & 0 & 1.000 & 1.000 \\
Verifier repair on RAG (gpt-4o) & 286 & 2 & 0 & 0.500 & 1.000 \\
Live inspection (mini) & 286 & 31 & 12 & 0.005 & 0.059 \\
Value sampling (mini) & 286 & 50 & 8 & $<$0.001 & $<$0.001 \\
WHERE testing (mini) & 286 & 20 & 13 & 0.296 & 1.000 \\
Verifier loop (mini) & 286 & 23 & 11 & 0.058 & 0.576 \\
\bottomrule
\end{tabular}}
\end{table}

\paragraph{Statistical significance.}
Table~\ref{tab:significance} reports exact McNemar tests on the answerable requests that both configurations ran, with Holm correction over all rows. Four comparisons survive correction on the full benchmark: GLIMPSE with either scout against RAG with gpt-5.5, the generator upgrade within RAG, and the removal of value sampling. The removal of live inspection ($p_{\mathrm{Holm}}=0.059$) and the agentic pipeline without live grounding against RAG on the hand-written set ($0.050$) are borderline. Navigation versus retrieval, mini versus gpt-5.5, and verifier repair of RAG plans are not significant, which is the result the loop hypothesis predicts.

\begin{table}[t]
\centering
\small
\caption{Efficiency per query on all queries (median latency; mean tokens{,} tool calls and cost). Lowest value per column in bold.}
\label{tab:efficiency}
\resizebox{\columnwidth}{!}{%
\begin{tabular}{lrrrrr}
\toprule
System & p50 lat. (s) & In tok. & Out tok. & Tool calls & \$ \\
\midrule
RAG + gpt-4o (2025 system) & \textbf{17.4} & \textbf{11{,}670} & 1{,}561 & -- & 0.0448 \\
RAG + gpt-5.5 & 63.9 & 16{,}487 & 5{,}802 & -- & 0.2565 \\
GLIMPSE + gpt-5.5 (navigation scout) & 36.2 & 31{,}687 & \textbf{1{,}489} & 15.1 & 0.1550 \\
GLIMPSE + gpt-5.5 (retrieval scout) & 37.5 & 50{,}558 & 1{,}496 & 16.6 & 0.2290 \\
GLIMPSE + gpt-5.4-mini & 28.5 & 49{,}168 & 2{,}439 & 17.1 & \textbf{0.0335} \\
\bottomrule
\end{tabular}}
\end{table}

\begin{figure}[t]
\centering
\includegraphics[width=\columnwidth]{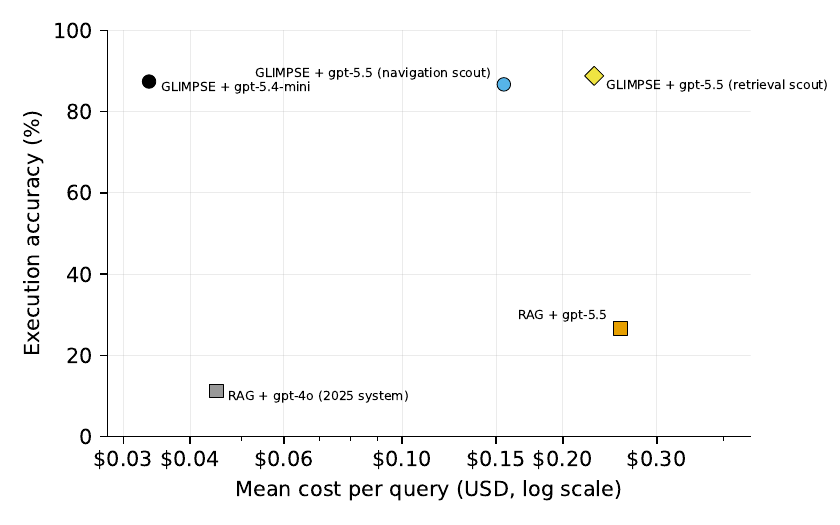}
\caption{Cost per query (log scale) against execution accuracy for the five main systems on the full benchmark. GLIMPSE with gpt-5.4-mini is the cheapest; RAG with gpt-5.5 is the most expensive.}
\label{fig:cost}
\end{figure}

\paragraph{Cost and latency.}
Table~\ref{tab:efficiency} and Figure~\ref{fig:cost} report the costs. The agents make 15--17 tool calls per request and read 2.7--4.3 times the input tokens of the 2025 system, part of it served from the prompt cache. Median latency rises from 17\,s (RAG, gpt-4o) to 28--38\,s. Reasoning-model latency affects the RAG pipeline too: with gpt-5.5 its median is 64\,s, slower than every agentic configuration, and at \$0.26 per query it is the most expensive. For an analyst workflow that previously took hours, the difference between 17\,s and 30\,s does not matter. The difference between a plan that returns the right parcels and one that silently returns none does.

\paragraph{Error analysis.}
We classified every failed answerable request by mechanism. RAG with gpt-5.5 failed 210 of them:
\begin{itemize}
    \item 70 were \emph{silent} failures: valid queries that return no features because of a guessed literal (Section~\ref{sec:baseline});
    \item 60 had a WHERE clause that did not execute, mostly because of an invented field;
    \item 46 returned a non-empty but wrong set;
    \item 21 used the wrong target layer and 12 a dead one.
\end{itemize}
Silent failures are the most dangerous for analytics, because an empty result reads as a valid answer (``no qualifying features''). GLIMPSE (gpt-5.5, navigation) failed 38 requests, and only one of them was a silent empty result. Its residual failures are semantic: 22 returned a set of the wrong size, 8 used a different target layer, and 6 failed to execute because FEMA's flood-hazard service returned server errors while we scored them, after retries.

\paragraph{Jurisdictional scoping.}
A failure type that the hand-written set did not expose is \emph{jurisdictional scoping}: deciding which geographic extent a request means, and bounding a national layer to it. The two gpt-5.5 agents are 11--13 points less accurate on the national-layer requests than on county layers (76.0\% and 80.0\% versus 89.0\% and 90.7\%). The errors take three forms:
\begin{itemize}
    \item \textbf{Substituting a local layer.} Asked for ``buildings'' in a municipal overlay district, the agents chose County A's own building-footprint layer instead of USA Structures in five of their six wrong-layer failures on national requests. The choice is defensible, and rule 3 of the scout prompt favors county layers, but execution accuracy compares feature IDs within the reference layer and cannot credit it.
    \item \textbf{Over-scoping.} The agents sometimes intersected a request naming a place shared by a city and county with the city boundary when the reference used the county, or added an extra administrative filter such as an effective-date flag.
    \item \textbf{Under-scoping.} A national tract filter without the county FIPS code, or a dropped constraint, returns too many features.
\end{itemize}
RAG fails the same requests earlier: it picks County A's 2010 tract layer, which has no density field, or writes an invalid area filter on the national layer, so 26 of its 41 national failures are wrong layers or queries that do not execute. Scoping is a semantic choice that grounding makes visible but cannot always resolve, and a user can correct it from the plan's \texttt{limitations} and rationale fields.

\section{Discussion}
\label{sec:discussion}

\paragraph{What drives the gain.}
The experiments point the same way. Putting the RAG pipeline's own retriever inside the loop recovers the full gain, and replacing it with navigation changes nothing significant. Giving the RAG generator the verifier's feedback without tools changes nothing. Downgrading the model inside the loop changes nothing, while upgrading it outside the loop gains 15 points. What remains is the loop itself: the agent searches, looks at the candidate layer's live schema and data, samples stored values, and tests its own WHERE clauses before committing. Its effect grows with the number of tool calls it may make, and its most valuable step is the one that reads the stored values, because the codes that decide correctness are exactly what neither a summary index nor a model's prior contains. Keyword search is the cheaper search tool here, because its results are short, but either search method works when the agent can check what it finds. The catalog is small (730 layers), so we cannot yet say which search method scales better.

\paragraph{The benchmark taught us the same lesson.}
Two of our own annotation errors were exposed by GLIMPSE. The first: we had labeled ``parcels inside the specified airport noise contour'' in County B as unanswerable, because keyword searches for \emph{noise} found only County C layers. The agent found an airport overlay layer in that county, inspected it, and discovered the requested noise zone. The second: we had overlooked County B's second authoritative parcel layer. We relabeled one query and added alternatives in a single adjudication pass applied to all systems. Execution-based, multi-reference scoring is essential when several layers can legitimately answer the same request.

\paragraph{Catalog drift is an evaluation hazard.}
Any benchmark built on live public GIS services decays. In 13 months, 51.8\% of the layer URLs in our catalog stopped resolving. This headline figure reflects a single event: 374 of the 378 dead layers sat on County C's REST server, which was retired. Elsewhere decay was gradual: 10\% of County B's layers and 3\% of County A's became unusable (5.3\% overall outside County C), through deleted layers, a schools layer that now requires a token, and a national wetlands service that returned HTTP 503 throughout the study. Both kinds of drift matter, because a static index cannot detect either. We cached service responses for the retrospective evaluation, and we recommend that geospatial agent benchmarks publish service snapshots in the same way. Drift is also recoverable: most dead layers were republished rather than deleted. With web discovery, the agent found county and city layers on their official ArcGIS Online accounts and completed all three drift requests. A static index cannot follow such moves; an agent that validates candidates live can.

\paragraph{Threats to validity.}
\begin{itemize}
    \item \textbf{Benchmark authorship.} The hand-written requests and the generator's concept lists were written by the system's authors, and the benchmark covers three counties, with generated requests from only two and catalog drift concentrated in the third. The generator decides answers by execution, not by a model, and never calls the systems under test, but the concepts reflect what we thought to ask.
    \item \textbf{Geographic context and verification.} Place resolution relies on configured mappings within the supported catalog. We do not evaluate arbitrary place names, requests without sufficient location context, or a clarification dialogue for ambiguous names and municipalities spanning counties. The mapping is discovery context, not an authoritative boundary determination. The runtime verifier does not independently establish that a plan covers the intended area; geographic errors can survive its checks and are measured by execution accuracy. The results therefore do not establish universal location understanding or guaranteed geographic correctness.
    \item \textbf{Metric.} Execution accuracy compares feature IDs within the reference's target layer. It cannot credit an equivalent answer from a different layer, such as county building footprints instead of USA Structures, so it understates accuracy for every system on such requests.
    \item \textbf{Server availability.} FEMA's flood-hazard service returned server errors on some heavy spatial queries while we scored plans, even after retries. These count as failures for every system under the same rule and affect about 2\% of the GLIMPSE configurations' requests.
    \item \textbf{Catalog size.} The catalog has 730 layers on 13 servers. We have not tested whether either search method, lexical or dense, scales to catalogs one or two orders of magnitude larger, such as a statewide portal or all of ArcGIS Online.
    \item \textbf{Ablation scope.} The step removals and the tool budget use gpt-5.4-mini only, and the repair baseline uses gpt-4o only. The budget also limits discovery, so its low end does not isolate grounding.
    \item \textbf{Adjudication.} Alternatives for the hand-written set were added after inspecting outputs from both systems. We restricted adjudication to layer-level ambiguities and applied every change to all systems. Generated requests were not adjudicated.
    \item \textbf{Prompt knowledge.} The baseline's 2025 prompts embed a vacant-land code and a canonical example request, which favors the baseline on the hand-written set.
    \item \textbf{Non-determinism.} Model outputs are non-deterministic, and we report a single run per configuration. We therefore report Wilson intervals and paired exact tests rather than point differences.
\end{itemize}

\paragraph{Deployment notes.}
Publishing MAF agents as Foundry prompt agents (\texttt{to\_prompt\_agent}) required disabling strict JSON-schema mode for function tools with optional arguments. A hosted prompt agent also rejects per-request \texttt{response\_format}: the output schema must be part of the published definition. Key-based authentication had been disabled on the 2025 Azure OpenAI resource in the meantime, so the baseline had to be moved to Entra ID tokens before it could be rerun. Such operational drift affects reproducing agent systems as much as data drift does.

\section{Conclusion}
\label{sec:conclusion}

We revisited a 2025 proof-of-concept RAG system that turns natural-language ArcGIS data-retrieval and analytics requests into executable operation plans, and re-implemented it as GLIMPSE, a tool-grounded agentic workflow on the Microsoft Agent Framework and Microsoft Foundry. The facts that decide correctness are exact identifiers, stored codes, and whether a service is still online, and a single retrieval pass over summaries contains none of them. On a 291-request benchmark with execution-verified references, letting agents search the catalog, inspect live schemas, sample values, and test their own queries raised execution accuracy from 11--27\% to 87--89\%. Controlled experiments locate the gain in this loop. The same dense retriever that failed in the RAG pipeline succeeds inside it; verifier feedback without tools does not help; the two tested models achieved similar observed accuracy inside it; and accuracy grows steadily with the interaction the agent is allowed, with value sampling the most valuable step. The loop also gave the new system something the RAG pipeline structurally lacked: awareness that a retired server had taken half of its catalog offline. Extended with validated discovery through ArcGIS Online and web search, it completed every request whose catalog layers had moved.

Future work includes:
\begin{itemize}
    \item Scoring that credits equivalent layers, and scoring discovered layers against references.
    \item Caching discovery results as a self-healing catalog.
    \item Extending the plan language beyond three predicates (overlay areas and aggregation).
    \item Evaluating on more jurisdictions with independent annotators and concept lists.
    \item Testing lexical and dense search tools on catalogs one to two orders of magnitude larger.
\end{itemize}

\begin{acks}
We thank Raimondas Lencevicius for reviewing the paper and providing valuable feedback.
\end{acks}

\bibliographystyle{ACM-Reference-Format}
\bibliography{references}

\appendix
\section{Example Trace}
\label{app:trace}

One generated request asked for commercial buildings inside a study area but outside a flood hazard zone. In a local gpt-5.5 run, the scout located a building layer and two boundary layers. The composer inspected the layers, sampled attribute values, and tested its filters. The plan first restricted the building layer to the requested county and use, then retained buildings intersecting the study area and removed those intersecting the flood zone. The verifier reported no issues; separately, the executor's feature set matched the stored reference. For the same request, the baseline selected parcels rather than buildings and guessed field names that the services rejected. This distinction matters: a service can accept a filter, but only comparison with a reference tests whether it returns the intended features.

\section{Reproducibility}
\label{app:repro}

\paragraph{Release availability.}
The planned code and benchmark release is maintained at \url{https://github.com/mmehdizadeh_microsoft/GLIMPSE-Public-Candidate}. At the time of this revision, the repository is private pending contractual, confidentiality, data-redistribution, and publication clearance. It contains the genericized GLIMPSE implementation and the original GeoPlan-Bench artifacts for review, but excludes the 2025 baseline, original catalog, model-run logs, and raw REST response cache. Because its prompts and catalog handling differ from the evaluated system, this candidate is not yet a complete reproduction package for the reported results. Submission to arXiv does not itself authorize public release.

The evaluated implementation is maintained separately from this release candidate. Its project repository contains the code, benchmark, reference executions, predictions, and ArcGIS response cache used in the study, organized as follows:
\begin{itemize}
    \item \texttt{maf-foundry/}: GLIMPSE.
    \item \texttt{legacy/langgraph\_native\_geo\_agents/}: the 2025 baseline.
    \item \texttt{benchmark/build\_benchmark.py}: the queries, references, and adjudication notes.
    \item \texttt{eval/}: the runners and the scorer.
\end{itemize}
Software versions: Microsoft Agent Framework \texttt{agent-framework-core} 1.19.0, \texttt{agent-framework-foundry} 1.13.1, and \texttt{azure-ai-projects} 2.6.1. Layers registered by web discovery are stored with their source and stable IDs in \texttt{maf-foundry/.cache/external\_layers.json}. Model deployments: gpt-5.5 (2026-04-24), gpt-5.4-mini (2026-03-17), gpt-4.1 (2025-04-14), gpt-4o (2024-11-20), and text-embedding-3-large, all Azure Global Standard.

\end{document}